\documentclass[10pt,letterpaper]{article}
\usepackage[preprint,nonatbib]{neurips_2024}
\usepackage[T1]{fontenc}
\usepackage{amsmath,amssymb,booktabs,tabularx,array,xcolor,microtype,graphicx,tikz,pgfplots}
\pgfplotsset{compat=1.18}
\usepgfplotslibrary{groupplots}
\usetikzlibrary{arrows.meta,positioning}
\usepackage[colorlinks=true,allcolors=blue!50!black]{hyperref}
\definecolor{draftgray}{RGB}{90,90,90}
\definecolor{modelblue}{HTML}{1F77B4}
\definecolor{timeorange}{HTML}{FF7F0E}

\newcommand{\kybos}{Kybos}
\newcolumntype{Y}{>{\raggedright\arraybackslash}X}
\makeatletter
\renewcommand{\@notice}{}
\makeatother

\title{Mimicking Human Solving Techniques\\for the Rubik's Cube}
\author{Pranav Azad\\
Computer Science and Data Analytics\\
Dickinson College, Class of 2027
\And
Eren Bilen\\
Data Analytics\\
Dickinson College}

\begin{document}
\maketitle
\begin{abstract}
Shortest-path solvers of the Rubik's Cube explore move combinations beyond what a human can reason through during a solve. In this paper, we introduce \kybos, a neural-network system trained on recorded human solves of the 3x3 Rubik's Cube. For a given scramble, \kybos\ predicts a solution path and assigns a time to each turn from predicted phase durations. The results show that \kybos\ solved 98.13\% of the random-state scrambles. The solution paths provided by \kybos\ were closer to recorded human solves in length and consecutive-face patterns than those produced by an exact shortest-path algorithm. Median lengths were 84 turns for \kybos, 82 for the human solver, and 18 for the shortest-path algorithm. The difference in consecutive-face patterns from the human solves was smaller for \kybos\ (RMSE 0.024) than for the shortest-path algorithm (RMSE 0.152) or DeepCubeA (RMSE 0.131).
\end{abstract}

\section{Introduction}
Human Rubik's Cube solvers choose which pieces to solve and how to move them into place. Search methods and AI systems can find short solutions~\cite{korf,kociemba,autodidactic,deepcubea}, but deriving a new short path for every random scramble is not a practical human strategy. Speedsolvers draw on patterns they recognize and sequences of turns they have practiced. Their solutions reflect the methods they have learned and the choices they make as the pieces move. We ask whether an AI system can learn these choices from human solving data and use them to generate complete solutions with an estimated time for every turn.

\begin{figure}[p]
\centering
\makebox[\textwidth][c]{\includegraphics[width=\dimexpr\paperwidth-8mm\relax]{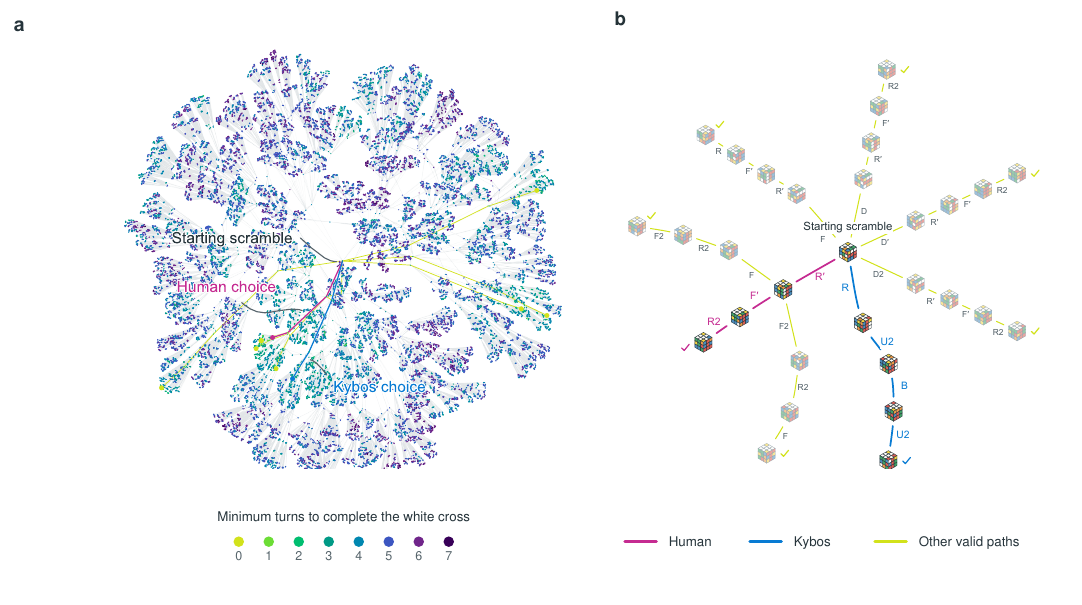}}
\caption{Human and \kybos\ routes to a completed white cross. \textbf{a,} The 46,741 distinct cube states reachable from one test scramble in at most four face turns, connected by 103,032 legal one-turn links. Dot colors give the minimum number of turns needed to complete the white cross; in both panels, magenta and blue highlight the recorded human and \kybos\ routes, which complete it in three and four turns, respectively. In both panels, yellow links show other valid paths before the cross is completed; moves that preserve an already completed cross are gray. \textbf{b,} Selected routes from the same scramble, with each cube showing its actual upper, front, and right faces. Checkmarks mark completed crosses. The schematic retains eight routes of three or four turns, reaching eight distinct full cube states with a completed white cross. Consecutive turns of the same face are combined, and other legal connections are omitted for clarity. A clockwise, counterclockwise, or half turn of one face counts as one turn. Drawing positions and edge lengths do not measure distances between cube states.}
\label{fig:state-graph}
\end{figure}

The 3x3 Rubik's Cube has more than 43 quintillion possible positions~\cite{korf}. From any position, a solver can turn each of the six faces clockwise, counterclockwise, or halfway around. Figure~\ref{fig:state-graph} illustrates how quickly these choices branch. More than 46,000 distinct positions can be reached within four face turns of a single scramble. Different sequences can also reach the same position, so the possible routes do not form a simple tree. Even a smaller goal, arranging the white edges into a cross, can be reached through several routes that leave the remaining pieces in different positions. Completing that cross still leaves choices about how to solve the rest of the cube.

\renewcommand{\floatpagefraction}{0.95}

Human speedsolvers often work through recognizable stages. The most widely used speedsolving method is CFOP, named for Cross, First Two Layers, Orientation of the Last Layer, and Permutation of the Last Layer~\cite{jperm}. The solver first builds a cross, then places four corner-edge pairs to complete the first two layers, then orients and places the last-layer pieces~\cite{fridrich}. When building the first two layers, the solver decides which pair to place next and how to insert it. To finish the last layer, the solver chooses memorized sequences of turns, called algorithms, that match the remaining pieces. Following the same method still allows different choices within each stage.

Research on computer cube solving has developed powerful methods for finding short routes through these positions. Korf's pattern-database approach stores the minimum turns needed to solve selected groups of pieces and uses these distances to guide a search for a shortest solution~\cite{korf}. Kociemba's two-phase algorithm first moves the cube into a restricted set of positions and then completes the solution using a smaller set of turns~\cite{kociemba}. This organization makes short solutions easier to find, although the standard algorithm does not guarantee the shortest possible solution. Both approaches use the mathematical structure of the puzzle to reduce the search. Their success establishes that a computer can find efficient solutions across many starting positions.

Neural approaches have also learned to guide cube solving without human demonstrations. Autodidactic Iteration generates training positions by moving away from the solved cube, learns estimates of promising moves and positions, and combines its network with tree search~\cite{autodidactic}. DeepCubeA similarly learns from generated positions and uses its estimate of the remaining solution cost to guide search~\cite{deepcubea}. It solved every configuration in its reported test and found a shortest solution in 60.3\% of cases. These studies address the difficulty of learning to reach a goal that random moves are unlikely to encounter. Their training targets concern progress toward solving the puzzle. Predicting the moves a particular human would choose introduces a different learning objective. In chess, McIlroy-Young et al. trained Maia on human games and predicted human moves more accurately than chess engines such as Stockfish and Leela~\cite{maia}.

Building on this progress, we study whether AI can reproduce the strategies people use to solve the cube. This involves more than predicting a recorded sequence turn by turn. A human strategy can produce several solutions to the same scramble, and choosing a different pair or another familiar sequence does not necessarily change the approach being followed. Our goal is to learn the patterns that characterize these choices and reproduce them in complete solutions to new scrambles, including both how the human progresses through the puzzle and the time taken to perform the moves.

In this paper, we introduce \kybos{}, a neural-network system trained on human moves and timestamps to generate complete, timed solutions of the 3x3 Rubik's Cube. \kybos{} learns which turns to choose, which corner-edge pair to work on, and which sequence to apply to the last layer. Its predictions are applied to the cube, and the resulting positions become the inputs for subsequent predictions. The system follows the stages of CFOP used by the human who supplied the data. This approach allows us to investigate whether learning decisions within a human solving method can produce a successful solver whose solutions also resemble the human's. Figure~\ref{fig:architecture} shows the models and how their inputs and outputs connect.

\kybos{} uses seven networks for move prediction. Cross requires a network that predicts individual turns. During the first two layers, one network selects a pair and another predicts turns for placing it. Four further networks select complete move sequences for the last layer, dividing orientation and permutation into two stages each. We provide the stage order and the conditions that identify when each stage is complete. The networks learn which turn, pair, or sequence to choose from the human's solves. The distinction matters for interpreting the results: \kybos{} learns decisions within the supplied CFOP structure, and our experiments evaluate the complete system formed by those learned decisions and that structure.

We also train six timing networks, one for each solving stage. Each receives information about the moves in its stage and estimates how long the human would take to perform them. For a generated solution, we predict the stage durations and divide each duration among its turns. This produces a time assigned to every move, allowing the move sequence to be replayed at an estimated human pace. The timing models are trained on measured durations from human timestamps, rather than assuming that all stages proceed at the same speed. They estimate stage durations, however, and the equal shares assigned to individual turns do not independently predict pauses or changes in speed within a stage.

We evaluate \kybos{} through three questions. Can it solve a random scramble that was not used to train its networks? Does it reproduce the human solver's decisions and the characteristics of their complete solutions? How accurately does it estimate the time spent performing the moves? Comparisons with human behavior use a test set of complete solves kept separate from training and validation. All positions and timestamps from a solve remain in the same group. We also use a larger collection of randomly generated scrambles to examine completion across more starting positions. The random-scramble test measures solving performance; the human test set supplies the observed choices and times needed for behavioral comparisons.

On the random-scramble test, \kybos{} completed 9,813 of 10,000 attempts, achieving a 98.13\% success rate. The 187 incomplete attempts stopped during Cross or the first two layers. Every attempt that completed the first two layers also completed the last layer. This result shows that the decisions learned from human solves can work together to solve the cube across a broad collection of starting positions. It also distinguishes the ability to generate complete solutions from accuracy on individual predictions. A model may differ from the human's recorded choice and continue successfully, or make several plausible choices before reaching a position from which it fails to complete its stage.

On the human test set, \kybos{} matches 68.92\% of the recorded turns in 8,915 Cross decisions and 84.90\% in 37,693 first-two-layer decisions. Its pair selector matches the target-pair labels reconstructed from the human's solves in 74.28\% of those first-two-layer positions. For the last layer, the prediction is a complete sequence, and exact agreement ranges from 19.43\% to 72.60\% across the four stages. A sequence must match the recording in full to count as an exact match. Successful alternatives and different versions of a familiar sequence are counted as disagreements under that measure. We examine completion alongside agreement to distinguish predicting the recorded sequence from choosing another sequence that successfully completes the stage.

We next compare complete solutions from the same starting positions. \kybos{} completed 863 of the 881 human test scrambles, and we compare those solutions with the human's and with exact shortest paths. The median lengths are 84 turns for \kybos{}, 82 for the human, and 18 for the shortest-path algorithm. Figure~\ref{fig:routes} shows that the resemblance also extends to progress toward the solved cube. The human and \kybos{} often remain many turns from the solved state until late in their solutions, when the remaining distance falls rapidly. A shortest path reduces that distance at every turn. These comparisons show how complete solutions differ even when all three methods reach the same final state.

The ordering of face turns provides another comparison beyond solution length. For each face, we measure how frequently it is followed by a turn of each of the six faces. Comparing these probabilities with the human's gives a root-mean-square error of 0.024 for \kybos{} and 0.152 for the shortest-path algorithm. These values summarize the difference across the face-pair probabilities shown in Figure~\ref{fig:routes}. They show that \kybos{} reproduces recurring patterns in the human's sequences more closely under this measure. They do not measure agreement on every move or the distance between complete routes. Together with the move-agreement and solution-length results, they provide evidence at several levels of solving behavior.

For timing, we compare predictions with the durations measured from the human's timestamps. The timing models receive the human's recorded moves in this evaluation, keeping differences in move choices separate from errors in estimating duration. Mean absolute error is 0.730 seconds for Cross and 1.524 seconds for the first two layers, with errors of 0.216--0.447 seconds across the four last-layer stages. We then apply the same models to \kybos{}'s generated sequences. Figure~\ref{fig:profile} compares these estimated times with human times across the solving stages. This gives the system a way to represent the pace of a solution as well as the moves it contains, with timing accuracy evaluated at the stage level.

Our contributions are threefold. First, we show that a neural-network system trained on human move choices can successfully solve the 3x3 Rubik's Cube from random scrambles. Second, we show that the resulting system reproduces characteristics of the human solver's decisions and complete solutions, supported by comparisons of recorded choices, solution lengths, progress toward the solved state, and consecutive face turns. Third, we use human timestamps to estimate solving time and assign a duration to every generated turn. Together, these contributions demonstrate a way to model both the decisions and timing of an experienced human speedsolver. They provide a basis for studying how a solving system can follow human behavior throughout a complete attempt, including the choices made between its starting and solved positions.

\clearpage
\renewcommand{\floatpagefraction}{0.7}
\section{Related Work}
\paragraph{Search-based cube solvers.}
The Rubik's Cube has been a test case for search algorithms designed to find short solutions. Korf combined iterative-deepening A* search with pattern databases that store the moves needed to solve selected groups of pieces. These stored distances help the algorithm eliminate branches that cannot lead to a shorter solution~\cite{korf}. Kociemba's two-phase algorithm reduces the search by first reaching a restricted set of cube states, then completing the solution with a smaller set of allowed turns. Its standard implementation finds short solutions without guaranteeing the shortest possible route~\cite{kociemba}. Rokicki et al. proved that God's Number for the 3x3 Rubik's Cube is twenty, meaning that every legal position can be solved in at most twenty face turns~\cite{godnumber}. In our study, we calculate the minimum number of turns needed to solve each position along human and \kybos\ routes.

\paragraph{Neural networks that guide cube search.}
Neural approaches learn information that guides the search for a solution. McAleer et al. introduced Autodidactic Iteration, which trains a network on generated cube states and uses its predictions to guide Monte Carlo tree search~\cite{autodidactic}. DeepCubeA learns an estimate of the remaining solution cost from states generated by moving away from the solved cube. It then uses that estimate in weighted A* search, solving every configuration in its test set and finding a shortest path in 60.3\% of cases~\cite{deepcubea}. Takano's EfficientCube predicts the last move applied during a random scramble and reverses its predictions during beam search~\cite{efficientcube}. Chervov et al. train a network to estimate a position score from random scrambling walks and use that score to rank candidate routes during beam search~\cite{chervov}. Johnson similarly learns a function from generated solution trajectories to guide evolutionary and hill-climbing search~\cite{johnson}. Zawalski et al. train their models on cube-solving routes generated by programs. Their BART networks propose future cube positions, and BERT networks predict turns between the current and proposed positions~\cite{hierarchical}. These studies demonstrate how learning can support successful cube solving without human demonstrations. \kybos\ uses human move choices as its training targets, which enables it to produce solution paths that more closely resemble human solves.

\paragraph{Human solving methods and timing.}
Human speedsolving draws on practiced sequences, recognition of familiar positions, and choices about which pieces to solve. Fridrich's description of CFOP explains how solvers adapt their choices to the current arrangement of pieces during the first two layers and recognize patterns when solving the last layer. It also reports average move counts and execution times for each stage~\cite{fridrich}. This account motivates examining both the route a solver takes and the time spent following it. A description of CFOP establishes the stages, but leaves choices about pairs, turns, and move sequences open. Our work uses human solves and their timestamps to model those choices and their timing, then examines how the generated solutions resemble the human routes.

\section{Methodology}
\begin{figure}[p]
\centering
\makebox[\textwidth][c]{\hspace*{2mm}\includegraphics[width=\dimexpr\paperwidth-8mm\relax]{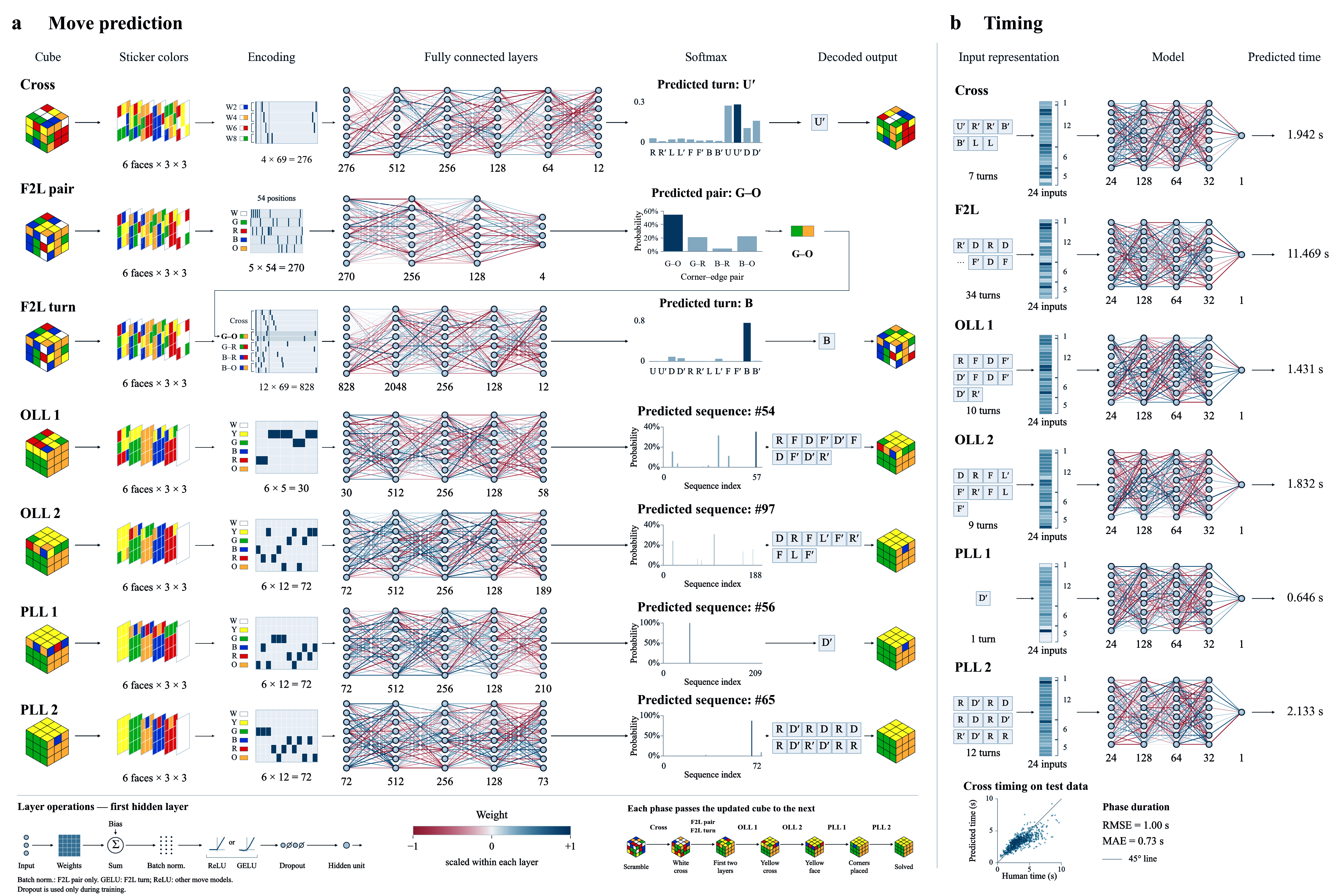}\hspace*{-2mm}}
\caption{Kybos's move and timing networks. \textbf{a,} Seven move networks map encoded cube states to turn, target-pair, or move-sequence probabilities and decoded predictions. Inputs are human phase-entry states from one test solve, rather than consecutive states of an autonomous solve. Output cubes result from replaying each predicted turn or sequence. \textbf{b,} Six independent timing networks estimate phase durations from 24 move-sequence features, grouped as total turns (1), turn-type counts (12), face counts (6), and sequence statistics (5). Cross and F2L timing inputs are generated phase sequences for the same scramble; OLL and PLL inputs are the decoded sequences shown in panel a. All six displayed times are model predictions. The Cross timing inset compares predicted and observed phase durations on test data; the diagonal is the 45-degree line. Printed dimensions give full layer widths; selected units represent each large layer. Connections show learned weights: blue is positive and pink negative, with thickness scaled within each matrix. The operation key describes the first hidden layer: batch normalization is used by F2L pair selection, GELU by F2L turn prediction, and ReLU by the other move models. Dropout is used only during training. The cube strip shows phase handoffs in a completed Kybos solve.}
\label{fig:architecture}
\end{figure}

\kybos\ combines seven networks for move prediction with six networks for timing prediction (Figure~\ref{fig:architecture}). The Cross and F2L models predict individual turns, with an additional F2L network selecting which corner-edge pair to solve. The OLL and PLL models select complete move sequences based on the arrangement of the last-layer pieces. Once the solution has been generated, the timing models estimate the duration of each phase. We distribute these estimates across the turns within each phase to produce a timed solution.

\clearpage
\subsection{Data}
One of the authors completed all human solves used in this study during summer 2025. The human solver used CFOP and averaged approximately 18--25 seconds per solve. A Bluetooth smart cube connected to csTimer recorded each move and its timestamp~\cite{cstimer}.

csTimer stores each solve as a scramble followed by an ordered sequence of turns and timestamps. Each turn is identified by its face and direction, with a timestamp in milliseconds measured from the first recorded move. For example, \texttt{R@750} records a clockwise turn of the right face 750 milliseconds after the first move. Differences between consecutive timestamps give the intervals between turns.

We organize these recordings into a table with one row per turn, containing the solve identifier, the move, its timestamp, and the cube's resulting position. We calculate these positions by applying the scramble and each successive turn, tracking the locations of all 54 stickers. Each solve is then divided into its CFOP phases.

The dataset contains 3,522 unique complete solves. We assign 2,113 to training, 528 to validation, and 881 to testing, corresponding to a 60/15/25 split. All moves, phase sequences, and timestamps from a solve remain in the same group, and solves with identical starting positions are kept together. We use the training data to fit the networks, validation data to select their saved weights, and the test data to measure their predictions. Appendix~\ref{app:reproducibility} reports the retained records, move counts, and observed times by phase and split.

\subsection{Move Prediction}
We encode the cube according to the pieces each model must solve. The Cross model's goal is to place the four white edges correctly around the white center. For each white-edge sticker, we encode its color using six values, its identity within that color using nine values, and its location using 54 values. Each group contains a 1 for the observed value and 0s elsewhere. The four stickers therefore produce $4 \times (6+9+54)=276$ input values. From this input, the network learns to predict the human's next turn among 12 possible clockwise and counterclockwise face turns. After each turn, the controller checks whether all four white edges are in their correct positions.

Once the cross is complete, the next phase is F2L. F2L first requires choosing a corner-edge pair from the four possible pairs and moving it into place. The pair-selection network uses 270 input values, representing five color channels across 54 sticker positions, with yellow omitted and selected positions set to zero. It predicts which of the four pairs to solve. The move network then tracks four cross stickers and two stickers from each of the four pairs. Using the same 69-value encoding per sticker gives $12 \times 69=828$ inputs. The selected pair occupies fixed slots in this input, identifying the pair to work on. Including the other pairs and the cross gives the network information about pieces already solved. The move network outputs one of 12 face turns. After each turn, the controller checks whether the selected pair is correctly placed and the cross remains complete. Once these conditions are met, \kybos\ selects another unsolved pair. F2L ends when all four pairs and the cross are solved.

The last-layer inputs follow the same principle. OLL 1 aims to form the yellow cross, so its input encodes the colors at the four edge positions and the center of the yellow face. Six color values at each of these five positions give 30 inputs. OLL 2 aims to complete the yellow face and uses 72 inputs for the colors at 12 corner-sticker positions. PLL 1 and PLL 2 each use 72 inputs from the sticker positions relevant to placing the remaining pieces. These networks predict a numerical label identifying the complete move sequence the human performed during that phase. The saved catalogs contain 58 sequence variants for OLL 1, 189 for OLL 2, 210 for PLL 1, and 73 for PLL 2. The controller checks for a yellow cross after OLL 1, a complete yellow face after OLL 2, correctly placed last-layer corners after PLL 1, and a solved cube after PLL 2.

\subsection{Time Prediction}
We use the timestamps from human solves to estimate how long a human would take to perform \kybos's generated moves. We train six timing networks, one for each phase: Cross, F2L, OLL 1, OLL 2, PLL 1, and PLL 2. Each network learns the relationship between the moves performed during its phase and the duration measured from the human's timestamps.

We encode each phase's move sequence as 24 numerical inputs. These include the total number of turns, counts for each of the 12 turn types, and counts for each of the six faces. The remaining inputs record the number and proportion of counterclockwise turns, consecutive turns on the same face, changes between faces, and the number of different faces used. Each network receives these inputs through three hidden layers of 128, 64, and 32 units and produces one output for the phase's duration.

During training, we apply a logarithmic transformation to the recorded durations and standardize them. This reduces the difference in scale between short and long solves. We train the networks using Adam and a smooth-$L_1$ loss, which limits the influence of unusually large prediction errors. The output is converted back to milliseconds before use.

For a new scramble, \kybos\ first generates the solution and then calculates the same 24 inputs from the moves in each phase. The timing networks predict the phase durations, which we divide by the corresponding number of turns. Each turn within a phase receives an equal share of its predicted duration, producing a complete solution with a time assigned to every turn.

\subsection{Running a Complete Solve}
We connect the separately trained models through the cube positions they produce during solving. The Cross model predicts one turn at a time, with the cube updated before each subsequent prediction. Once the four white edges are correctly placed, the resulting position becomes the input to the F2L pair-selection network.

F2L requires the pair-selection and move-prediction networks to work together repeatedly. The first chooses an unsolved corner-edge pair, and its choice identifies the target in the second network's input. The move network then predicts turns for that pair, receiving the updated cube after each turn. When the pair is correctly placed and the cross remains complete, the pair selector receives the new position and chooses another unsolved pair. This interaction continues until the cross and all four pairs are solved.

The four last-layer networks operate in sequence. Each selects a complete move sequence for the position left by the preceding stage. We apply that sequence before constructing the input for the following network, skipping any stage whose required arrangement is already present. Throughout solving, we retain the generated moves by phase. These sequences supply the inputs to the six timing networks, so the estimated durations reflect the moves \kybos\ actually chooses. Section~3.3 describes how these durations are assigned to individual turns.

During Cross and F2L, the move network assigns a score to each possible turn. \kybos\ considers these turns in score order and prefers a turn that reaches a cube position not yet visited during the current attempt. This helps prevent repeated sequences that make no progress. During each solve, \kybos{}'s own moves change the positions used for its next predictions, so errors can accumulate~\cite{dagger}. We also limit how many turns and attempts the system can use to complete a phase. If the phase remains incomplete after these limits are reached, the solve ends and is recorded as unsuccessful. Appendix~\ref{app:reproducibility} gives the move-selection rules and stopping limits used in the experiments.

\clearpage
\section{Results}
We separate three questions: Can \kybos\ solve a random scramble it has never encountered during training? Does it choose moves similar to those a human would make? Does it predict how quickly a human would perform those moves? We test \kybos's solving performance on 10,000 randomly generated scrambles. Separately, we use scrambles from the human test set to compare the solution paths produced by \kybos, the human solver, and a shortest-path algorithm. These comparisons examine the number of turns required and the patterns in their move choices.

\subsection{Evaluation Setup}
\paragraph{Random-state test.}
To test \kybos's reliability, we ran it on 10,000 randomly generated scrambles that were not used to train its networks. This larger test allows us to examine its solving performance across many more starting positions than the human test set provides. We measure how often \kybos\ solves the cube and how many turns its solutions require, and use unsuccessful attempts to identify the phases in which it encounters difficulty. At this stage, we evaluate its ability to solve the puzzle. Comparisons with human move choices and timing use the separate human test set.

\paragraph{Human move accuracy.}
Exact move agreement gives an incomplete measure of human solving behavior. A human solver has several ways to solve the same scramble and does not need to repeat the same sequence on every attempt. Exact agreement treats every difference from the recorded choice as an error, without distinguishing alternative human choices from moves that depart from human solving patterns. We therefore evaluate \kybos\ at two levels. First, we measure how often it predicts the human's recorded decisions. Second, we examine how closely its complete solutions resemble human solves in their length, progress toward the solved cube, and patterns of consecutive face turns. We compare the shortest-path algorithm using the same measures.

\paragraph{Timing error.}
We evaluate how accurately \kybos\ predicts the time a human takes to perform a sequence of turns. Each timing network receives the human's moves for its phase and predicts their duration, which we compare with the time measured from the recorded timestamps. Using the same moves keeps this comparison focused on timing rather than differences in move choices. We report mean absolute error (MAE) separately for each of the six phases, averaging the absolute difference between predicted and recorded durations over the test solves. These phase durations supply the timing estimates assigned to individual turns, as described in Section~3.3.

\subsection{Solving Performance}
\kybos\ solved 9,813 of the 10,000 random scrambles, achieving a 98.13\% success rate without extra recovery. Of the 187 unsuccessful attempts, 109 stopped during Cross and 78 during F2L. Every solve that completed F2L also completed the last layer. Table~\ref{tab:completion} reports these results by phase. The completed solutions had a median length of 83 turns.

\begin{table}[!htbp]
\centering
\refstepcounter{table}\label{tab:completion}
\includegraphics[width=240.25bp]{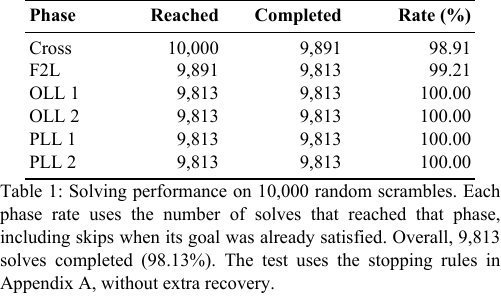}
\end{table}

\subsection{Similarity to Human Solving}

We next examine how closely \kybos\ reproduces the human solver's decisions on the test set. \kybos\ matches 68.92\% of Cross turns and 84.90\% of turns during the first two layers. It also chooses the same corner-edge pair as the human in 74.28\% of the evaluated positions (Table~\ref{tab:behavior}). These results show that \kybos\ learns both which pieces the human chooses to solve and which turns they use.

For the last layer, matching the human requires predicting an entire move sequence. Exact agreement ranges from 19.43\% to 72.60\% across the four phases. Several sequences can complete the same phase, and \kybos's highest-ranked sequence successfully completed its phase in every tested human position, including positions where its choice differed from the human's. The lower agreement rates thus include successful alternatives to the recorded sequence. Human sequences absent from \kybos's saved sequence catalogs also count as mismatches; Appendix~\ref{app:reproducibility} reports these cases.

\begin{table}[!htbp]
\centering
\refstepcounter{table}\label{tab:behavior}
\includegraphics[width=240.25bp]{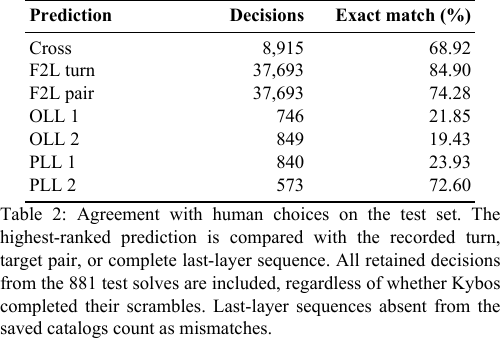}
\end{table}

\begin{figure}[p]
\centering
\makebox[\textwidth][c]{\includegraphics[width=183mm]{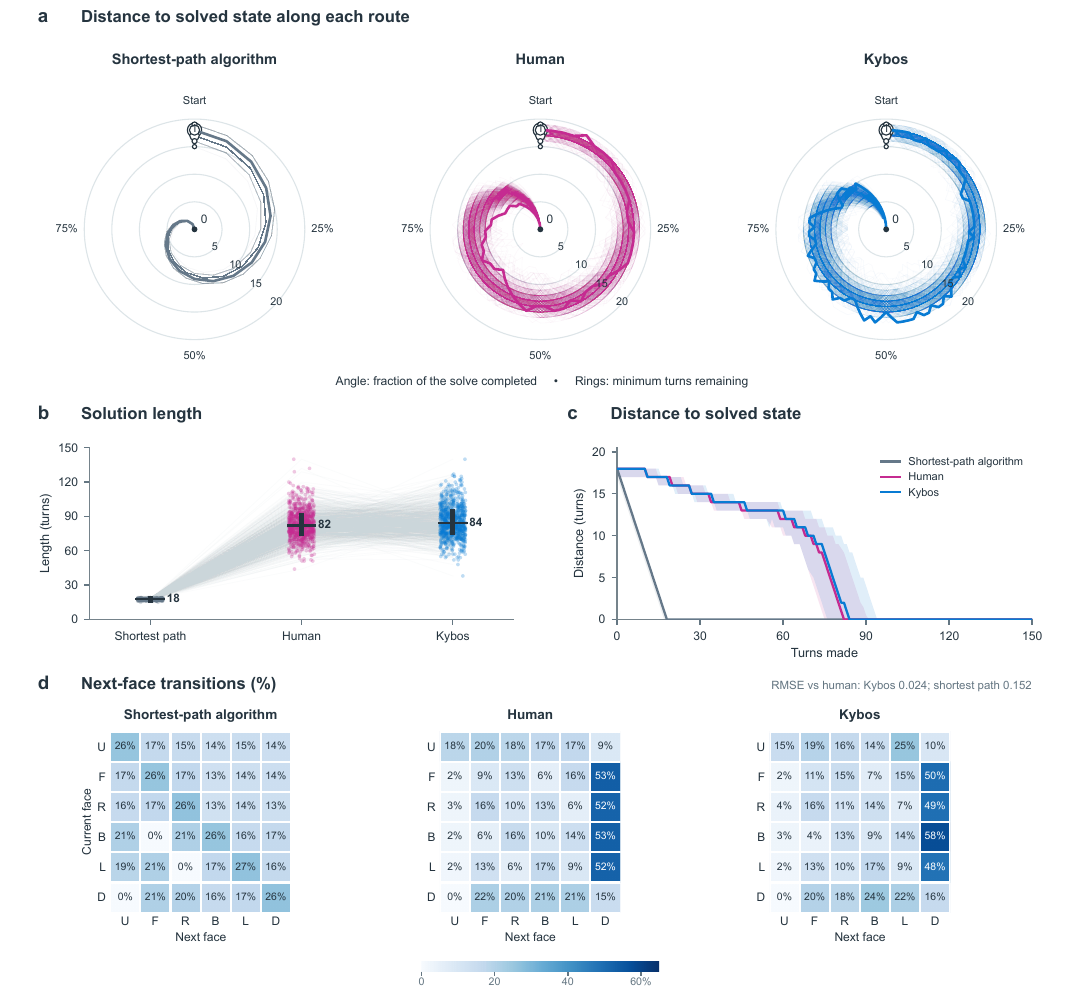}}
\caption{Routes and turn choices on the test set. One human participant, \kybos, and a shortest-path algorithm solve the same 863 starting states. The 18 test scrambles that \kybos\ did not complete are excluded. \textbf{a,} Each line traces a solve clockwise from the top. Angle is the fraction of its turns completed; radius is the exact minimum turns remaining. Open circles mark starts; dark lines show the same scramble. \textbf{b,} Paired points show solution lengths. Vertical bars span the interquartile range; horizontal marks and numbers show medians. \textbf{c,} Lines and shading show median distance to solved and interquartile range after each turn; solved cubes remain at zero. \textbf{d,} Row-normalized cells show the percentage of times the column face follows the row face. Only here, a half turn contributes two quarter-turn events (\texttt{R2} becomes \texttt{R}, \texttt{R}). U, F, R, B, L, and D denote cube faces. RMSE is computed over the 36 cell probabilities. In a--c, a 90$^\circ$ or 180$^\circ$ face turn counts once.}
\label{fig:routes}
\end{figure}

We then examine how these individual decisions produce complete solutions. \kybos\ completed 863 of the 881 test scrambles. Figure~\ref{fig:routes} compares its solutions with the human's solutions and those of a shortest-path algorithm on these same 863 scrambles. The median solution length is 84 turns for \kybos\ and 82 for the human, compared with 18 for the shortest-path algorithm. The resemblance also appears in their progress toward the solved cube. Both the human and \kybos\ often remain many turns from the solved state until late in a solution, when the remaining distance falls rapidly. A shortest-path solution reduces that distance with every turn (Figure~\ref{fig:routes}a--c).

The ordering of turns provides a further comparison. Figure~\ref{fig:routes}d shows how frequently each face follows the face just turned. Relative to the human's transition probabilities, \kybos\ achieves a root-mean-square error of 0.024, compared with 0.152 for the shortest-path algorithm. We also ran the DeepCubeA model on the same 863 scrambles and measured an RMSE of 0.131. \kybos{}'s consecutive-face patterns were closer to the human's than those of both search-based solvers.

\clearpage
\subsection{Timing Prediction}
Table~\ref{tab:timing} reports how accurately the timing networks predict the duration of each phase in human solves. MAE is 0.730 seconds for Cross and 1.524 seconds for F2L, with errors of 0.216--0.447 seconds across the four last-layer phases. These comparisons use the human's moves as input, so errors reflect the timing predictions rather than differences between human and generated solutions. The measurements evaluate phase durations; they do not establish the accuracy of the equal time shares assigned to individual turns.

\begin{table}[!htbp]
\centering
\refstepcounter{table}\label{tab:timing}
\includegraphics[width=240.25bp]{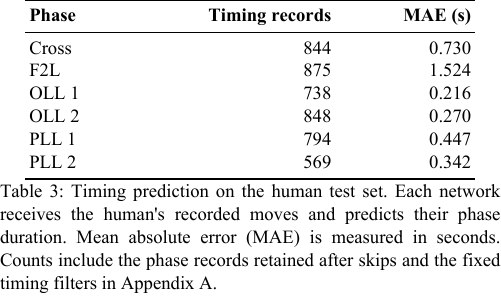}
\end{table}

\begin{figure}[!htb]
\centering
\makebox[\textwidth][c]{\includegraphics[width=170mm]{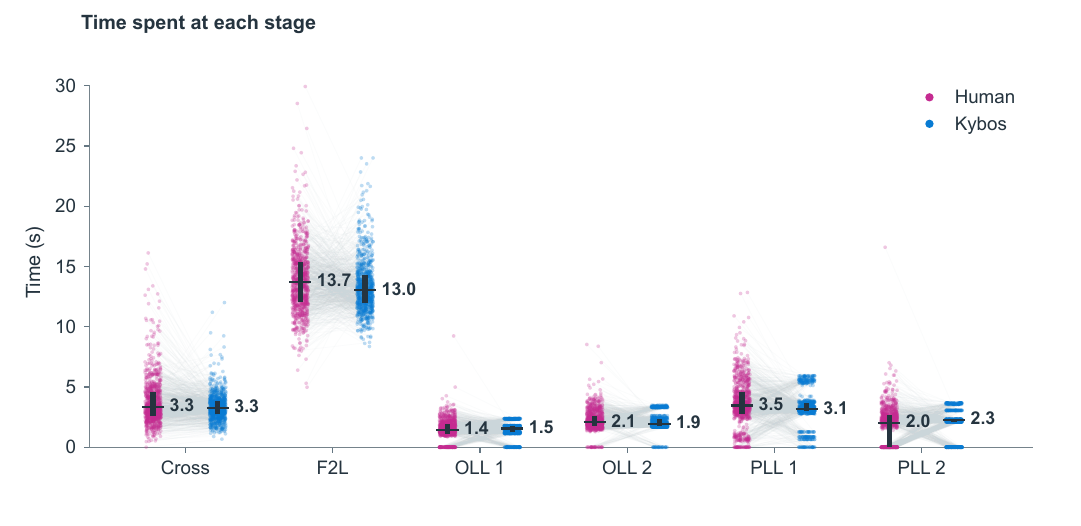}}
\caption{Time spent at each stage. Points show human and \kybos\ times for the same 863 completed test solves as Figure~\ref{fig:routes}. Within each stage, fine lines connect times for the same scramble; horizontal jitter separates overlapping points. Dark vertical bars span the interquartile range. Horizontal marks and adjacent numbers give the medians in seconds. Human times come from one solver; \kybos\ times are estimates for its generated move sequences. Skipped stages contribute zero. All stages of the 18 incomplete attempts are excluded.}
\label{fig:profile}
\end{figure}

Figure~\ref{fig:profile} compares human and \kybos\ times across the six solving stages. F2L takes the longest for both, with median times of 13.7 seconds for the human and 13.0 seconds for \kybos. Across the 863 completed test solves, the mean total assigned time is 25.42 seconds and the median is 25.26 seconds. The corresponding \kybos\ phase means and standard deviations appear in Appendix~\ref{app:reproducibility} (Table~\ref{tab:profile}).

\clearpage
\section{Discussion}
We demonstrate in this paper that data from human move choices can train a neural-network system to solve the 3x3 Rubik's Cube from random scrambles. \kybos\ solved 98.13\% of the random scrambles it was given. Most importantly, it solved them in a way common among Rubik's Cube speedsolvers, setting it apart from shortest-path solvers. Its median solution length was 84 turns, close to 82 for the human solver, compared with 18 for the shortest-path algorithm. \kybos\ uses a set of networks to work through the stages of CFOP, the most widely used speedsolving method and the one used by the solver who supplied the training data.

We supplement move prediction with six timing networks trained on timestamps from the human solves. These networks estimate how much time a human would spend in each CFOP stage. With time predictions combined with move predictions, \kybos\ is able to produce a complete human-like solve with both moves and speed.

Our data come from one experienced CFOP solver, so we cannot yet say how well \kybos\ would represent beginners, elite speedsolvers, or people who use methods such as Roux. We specified the CFOP stage order and the conditions for completing each stage, but the networks learned which turn or move sequence to choose from the human solves. The timing networks predict stage durations rather than individual pauses; each turn currently receives an equal share of its stage's predicted time. Training on more solvers and methods could test whether a system can learn other solving styles without a prescribed CFOP structure, including strategies that people can learn and use.

\clearpage
\appendix
\renewcommand{\thetable}{A\arabic{table}}
\renewcommand{\theHtable}{A\arabic{table}}
\setcounter{table}{0}
\section{Implementation and Reproducibility}
\label{app:reproducibility}
\subsection{Data Preparation and Split Statistics}
We used 3,522 distinct, complete solves from 25 smart-cube exports. Each solve contains a scramble, the turns made by the human solver, and a timestamp for every turn. We replayed the scramble and solution on a cube model to recover the position before each turn and identify the boundaries of the six CFOP phases. Half turns count as two turns; both receive the timestamp recorded for the original move.

We split the data by complete solve, assigning 2,113 solves to training, 528 to validation, and 881 to testing. Solves with the same starting position were kept in the same split. This division, generated with seed 20261003, was used for all thirteen networks.

The recorded turns provide the labels for next-turn prediction in Cross and F2L. For Cross, we use at most the final 15 turns before the cross is complete. In the four last-layer phases, the label is the full sequence of turns the human performed. Phases that were already complete are skipped. A sequence outside a network's saved catalog is excluded from its training loss but counted as a mismatch when we measure exact sequence agreement.

The F2L pair selector requires a label that the smart cube does not record: which corner--edge pair the solver was working on. We estimate this from the solution by identifying the next pair placed correctly and assigning that pair to the preceding turns. The labeling pass does not include the position after the final F2L turn. If turns remain without an observed pair placement, the procedure assigns the first pair not yet accounted for. Eighteen positions could not be assigned a pair and were removed from both F2L decision datasets. Pair-selection agreement therefore measures agreement with labels reconstructed from the solve, rather than with a directly recorded statement of the solver's intention. Table~\ref{tab:dataset} gives the number of records used for each network.

\begin{table}[!htbp]
\centering
\refstepcounter{table}\label{tab:dataset}
\includegraphics[width=262.15bp]{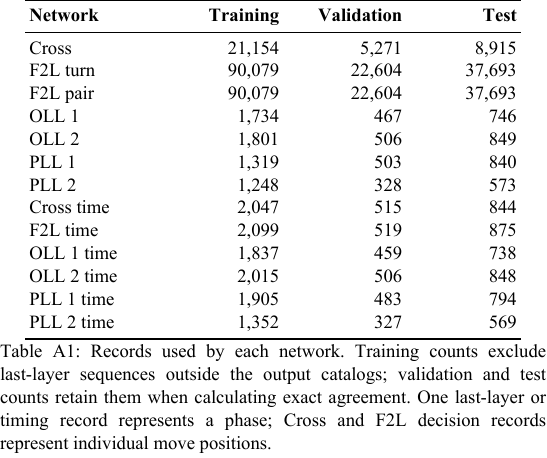}
\end{table}

We calculated phase durations from the timestamps at the phase boundaries. These durations include pauses between turns, but exclude inspection before the first turn and time after the final turn. A phase that was already complete has zero turns and zero duration. Table~\ref{tab:human-phases} reports the moves and durations across all solves before applying the model-specific filters.

\begin{table}[!htbp]
\centering
\refstepcounter{table}\label{tab:human-phases}
\includegraphics[width=360.15bp]{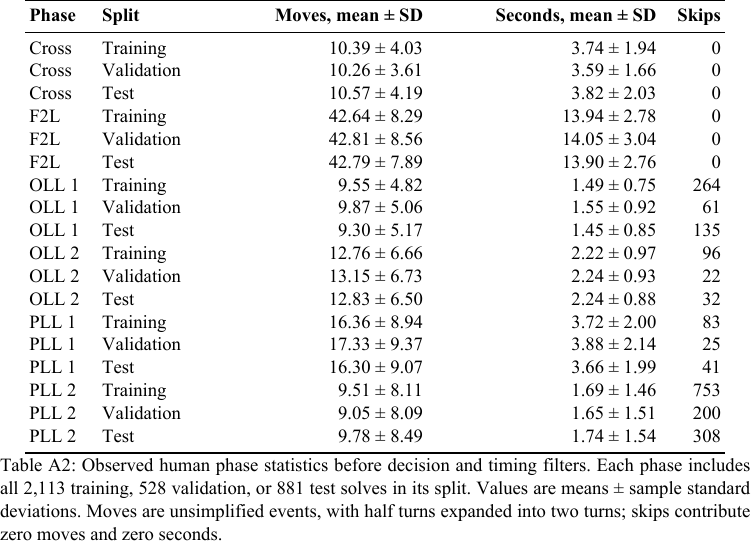}
\end{table}

For timing prediction, we excluded phases with fewer than two turns or with move counts or durations outside the limits in Table~\ref{tab:filters}. We fitted the input and duration scaling on the training split alone.

\begin{table}[!htbp]
\centering
\refstepcounter{table}\label{tab:filters}
\includegraphics[width=328.15bp]{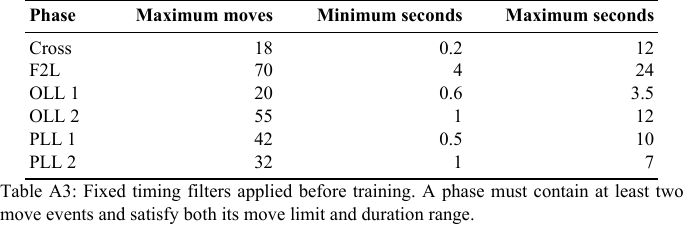}
\end{table}

\subsection{Network Sizes and Sequence Labels}
Table~\ref{tab:architecture} gives the architectures of the seven networks that choose \kybos's moves. The Cross and F2L turn networks each predict one of twelve possible face turns. A separate F2L network selects one of four corner--edge pairs. Each of the four last-layer networks selects a complete sequence of turns. The networks use different input sizes and hidden layers for these tasks, as shown in the table.

\begin{table}[!htbp]
\centering
\refstepcounter{table}\label{tab:architecture}
\includegraphics[width=396.00bp]{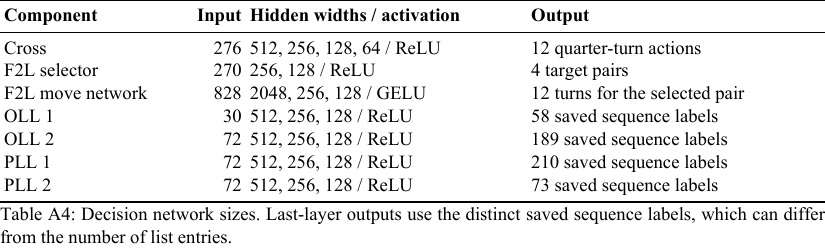}
\end{table}

The six timing networks have the same architecture but are trained separately for each CFOP phase. Each receives 24 features describing the turns in that phase and predicts its duration. The network has three hidden layers of 128, 64, and 32 units. It uses ReLU throughout, with batch normalization and dropout after the first two layers.

The last-layer networks predict sequences, rather than names of standard OLL or PLL cases. More than one sequence can solve the same case, so the number of output labels differs from the number of standard cases. A network can match the human's sequence exactly only if that sequence is in its saved list. Table~\ref{tab:catalog} gives the number of labels and shows how many human sequences fall outside each list in the training, validation, and test splits. Each model saves its label list in a fixed order, ensuring that a predicted output refers to the same sequence when the model is used.

\begin{table}[!htbp]
\centering
\refstepcounter{table}\label{tab:catalog}
\includegraphics[width=332.15bp]{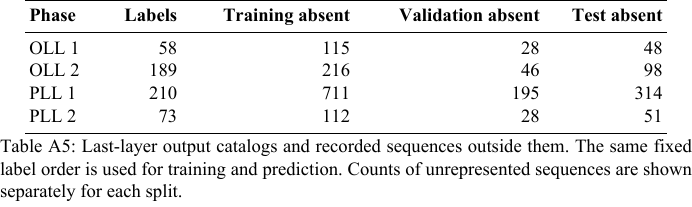}
\end{table}

\subsection{Training and Model Selection}
We trained each network to minimize its prediction loss using the Adam optimizer, with batches of 64 records. If the final batch contained only one record, we joined it to the preceding batch rather than discarding it. The seven decision networks used cross-entropy loss. The six timing networks used smooth-$L_1$ loss on log-transformed, standardized phase durations. Their 24 input features were calculated from each phase's turns before training. Table~\ref{tab:training} gives the learning rate, weight decay, epoch limit, and stopping rule for each group of networks.

\begin{table}[!htbp]
\centering
\refstepcounter{table}\label{tab:training}
\includegraphics[width=339.15bp]{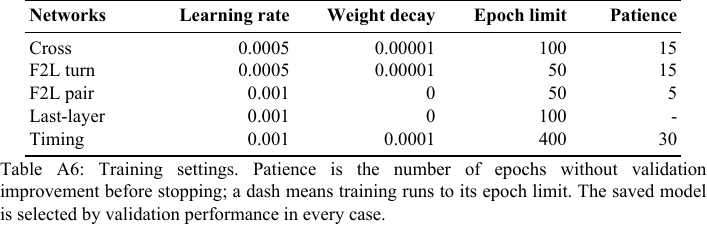}
\end{table}

We evaluated the networks on the validation split after every epoch. For all networks except the F2L pair selector, we saved the weights with the lowest validation loss. For the pair selector, we used the highest validation accuracy. Cross, F2L, and timing training could stop early according to the limits in Table~\ref{tab:training}; the last-layer networks ran to their epoch limits. For the timing networks, we also halved the learning rate after eleven consecutive epochs without an improvement in validation loss. We evaluated the test split only after selecting the saved weights.

Training used PyTorch 2.5.1 on a CPU with four threads. Each network used a seed derived from base seed 42 and its name. The saved checkpoints and training logs record the selected epoch, weights, output labels, and any scaling values needed to reproduce the reported predictions.

\subsection{Move Selection and Stopping Conditions}
A network can predict turns that return the cube to positions it has already visited. During Cross, \kybos\ therefore takes the highest-ranked turn that reaches a new position. If every candidate returns to a visited position, it takes the network's top choice. Cross ends when all four white edges are correctly placed. If that has not happened after 30 turns, the solve stops.

During F2L, the pair-selection network chooses an unsolved pair, and the move network predicts turns to place it. \kybos\ again prefers moves that reach new positions. When another suitable move is available, it also avoids a third identical turn or a fourth consecutive turn of the same face. An attempt ends when the pair is placed, after 30 turns, or after 18 turns without an increase in the number of solved pairs. A pair that remains unsolved is set aside while \kybos\ tries other pairs. It can be tried again after another pair is solved, for up to six rounds. F2L stops after 100 turns if any pair remains unsolved.

For each last-layer phase, \kybos\ uses the network's highest-ranked move sequence unless that phase is already complete. A solve succeeds only when every face has a single color. The reported evaluation includes the move-selection rules and limits above. It excludes the additional routines that retry Cross, search for an F2L insertion, restart F2L, or try further PLL 1 sequences.

\subsection{Evaluation Records and Generated Phase Profiles}
To test \kybos\ on random scrambles, we generated 10,000 3x3 Rubik's Cube scrambles using the cubing.js scramble generator (version 0.63.4)~\cite{cubing}. We ran \kybos\ on each scramble using the move-selection and stopping rules in Section~A.4, with additional recovery disabled. The reported 98.13\% completion rate includes all 10,000 attempts.

The 881 human solves in the test set let us compare \kybos's choices and time estimates with the human solver. These tests use the move and timing records retained under the filters described in Sections~A.1 and~A.2, including records from scrambles \kybos\ did not finish. Figures~\ref{fig:routes} and~\ref{fig:profile} compare complete solutions and therefore use the 863 test scrambles \kybos\ solved. For each scramble, the human, \kybos, and shortest-path solutions start from the same cube position. We also calculated the exact minimum turns remaining at every position plotted in Figure~\ref{fig:routes}. These distances were computed with the H48 solver in nissy-core, using the \texttt{h48h7} configuration set to return shortest solutions~\cite{nissy}.

Table~\ref{tab:profile} reports \kybos's generated moves and predicted time in each phase for those 863 solutions. Skipped phases count as zero. The move counts in the table preserve the generated sequence before adjacent turns of the same face are combined. These sequences average 98.37 move tokens (median 97); after combining those turns, the median solution length shown in Figure~\ref{fig:routes} is 84 turns. The times are predictions from the timing networks.

\begin{table}[!htbp]
\centering
\refstepcounter{table}\label{tab:profile}
\includegraphics[width=324.15bp]{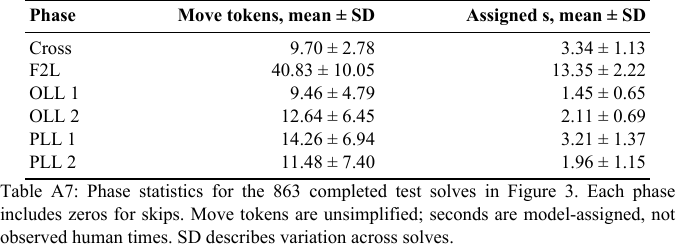}
\end{table}

\subsection{Software and Evaluation Records}
Our interactive website at \href{https://kyboscube.com}{kyboscube.com} shows \kybos{}'s solutions and the estimated time assigned to each turn. In earlier work on interactive cube-solving tools, Agostinelli et al. designed CDeepCubeA so children could choose which parts of the cube to solve next and test their own move sequences with an AI solver~\cite{learningpartner}. Lakkaraju et al. developed ALLURE, which combined a modified DeepCubeA solver with animated cube turns and written instructions to explain how to form a white cross~\cite{allure}. We designed ours in a way where users can race against \kybos{} on the same scramble and replay the moves it chose. It does not require a smart cube.

We saved the human solves, their training, validation, and test assignments, and the weights of all thirteen networks. The evaluation records contain \kybos's move and timing predictions for the human test set, along with its generated moves and completion outcome for every random scramble. We also saved the exact shortest-path distances and plotting data used in Figure~\ref{fig:routes}, so the tables and figures can be regenerated without repeating the cube searches.


\clearpage
\begin{thebibliography}{99}
\small
\bibitem{korf}
Richard E. Korf. Finding Optimal Solutions to Rubik's Cube Using Pattern Databases. In \textit{Proceedings of the Fourteenth National Conference on Artificial Intelligence}, pages 700--705, 1997. \url{https://cdn.aaai.org/AAAI/1997/AAAI97-109.pdf}.
\bibitem{kociemba}
Herbert Kociemba. The Two-Phase-Algorithm. \url{https://kociemba.org/twophase.htm}. Accessed September 28, 2026.
\bibitem{autodidactic}
Stephen McAleer, Forest Agostinelli, Alexander Shmakov, and Pierre Baldi. Solving the Rubik's Cube Without Human Knowledge. 2018. \href{https://arxiv.org/abs/1805.07470}{arXiv:1805.07470}.
\bibitem{deepcubea}
Forest Agostinelli, Stephen McAleer, Alexander Shmakov, and Pierre Baldi. Solving the Rubik's cube with deep reinforcement learning and search. \textit{Nature Machine Intelligence}, 1:356--363, 2019. \href{https://doi.org/10.1038/s42256-019-0070-z}{doi:10.1038/s42256-019-0070-z}.
\bibitem{jperm}
J Perm. CFOP Speedsolving Method. \url{https://www.jperm.net/3x3/cfop}. Accessed October 1, 2026.
\bibitem{fridrich}
Jessica Fridrich. My system for solving Rubik's cube. \url{https://ws2.binghamton.edu/fridrich/system.html}. Accessed September 28, 2026.
\bibitem{maia}
Reid McIlroy-Young, Siddhartha Sen, Jon Kleinberg, and Ashton Anderson. Aligning Superhuman AI with Human Behavior: Chess as a Model System. Proceedings of the 26th ACM SIGKDD International Conference on Knowledge Discovery and Data Mining, 2020. \url{https://doi.org/10.1145/3394486.3403219}.
\bibitem{godnumber}
Tomas Rokicki, Herbert Kociemba, Morley Davidson, and John Dethridge. The Diameter of the Rubik's Cube Group Is Twenty. SIAM Review, 56(4):645-670, 2014. \url{https://doi.org/10.1137/140973499}.
\bibitem{efficientcube}
Kyo Takano. Self-Supervision is All You Need for Solving Rubik's Cube. Transactions on Machine Learning Research, July 2023. \url{https://openreview.net/forum?id=bnBeNFB27b}.
\bibitem{chervov}
Alexander Chervov, Kirill Khoruzhii, Nikita Bukhal, Jalal Naghiyev, Vladislav Zamkovoy, Ivan Koltsov, Lyudmila Cheldieva, Arsenii Sychev, Arsenii Lenin, Mark Obozov, Egor Urvanov, and Alexey Romanov. A machine learning approach that beats Rubik's cubes. Advances in Neural Information Processing Systems, 38, 2025. \url{https://doi.org/10.52202/085713-5741}.
\bibitem{johnson}
Colin G. Johnson. Solving the Rubik's cube with stepwise deep learning. \textit{Expert Systems}, 38(3):e12665, 2021. \href{https://doi.org/10.1111/exsy.12665}{doi:10.1111/exsy.12665}.
\bibitem{hierarchical}
Michał Zawalski, Gracjan Góral, Michał Tyrolski, Emilia Wiśnios, Franciszek Budrowski, Marek Cygan, Łukasz Kuciński, and Piotr Miłoś. What Matters in Hierarchical Search for Combinatorial Reasoning Problems? Generative Models for Decision Making Workshop at ICLR, 2024. Revised arXiv version, 2025. \url{https://arxiv.org/abs/2406.03361v3}.
\bibitem{cstimer}
csTimer contributors. csTimer: Professional Speedcubing/Training Timer. Software. Accessed November 6, 2026. \url{https://github.com/cs0x7f/cstimer}.
\bibitem{dagger}
Stephane Ross, Geoffrey J. Gordon, and J. Andrew Bagnell. A Reduction of Imitation Learning and Structured Prediction to No-Regret Online Learning. Proceedings of the Fourteenth International Conference on Artificial Intelligence and Statistics, PMLR 15:627-635, 2011. \url{https://proceedings.mlr.press/v15/ross11a.html}.
\bibitem{cubing}
cubing.js contributors. \texttt{cubing/scramble}: Random-state scramble generation. \url{https://js.cubing.net/cubing/scramble/}. Study generator version 0.63.4; documentation accessed September 28, 2026.
\bibitem{nissy}
nissy-core contributors. nissy-core: The engine of Nissy, including the H48 optimal solver. Software. Accessed November 6, 2026. \url{https://github.com/sebastianotronto/nissy-core}.
\bibitem{learningpartner}
Forest Agostinelli, Mihir Mavalankar, Vedant Khandelwal, Hengtao Tang, Dezhi Wu, Barnett Berry, Biplav Srivastava, Amit Sheth, and Matthew Irvin. Designing Children's New Learning Partner: Collaborative Artificial Intelligence for Learning to Solve the Rubik's Cube. Proceedings of Interaction Design and Children, pages 610-614, 2021. \url{https://doi.org/10.1145/3459990.3465175}.
\bibitem{allure}
Kausik Lakkaraju, Thahimum Hassan, Vedant Khandelwal, Prathamjeet Singh, Cassidy Bradley, Ronak Shah, Forest Agostinelli, Biplav Srivastava, and Dezhi Wu. ALLURE: A Multi-Modal Guided Environment for Helping Children Learn to Solve a Rubik's Cube with Automatic Solving and Interactive Explanations. Proceedings of the AAAI Conference on Artificial Intelligence, 36(11):13185-13187, 2022. Demonstration Track. \url{https://doi.org/10.1609/aaai.v36i11.21722}.
\end{thebibliography}
\end{document}